\documentclass[journal]{IEEEtran}
\IEEEoverridecommandlockouts
\usepackage{amsmath,amssymb}
\usepackage{booktabs}
\usepackage[nocompress]{cite}
\usepackage{graphicx}
\usepackage{url}
\usepackage{xcolor}
\definecolor{red}{RGB}{160,0,0}
\DeclareRobustCommand{\rev}[1]{{#1}}

\begin{document}

\title{Compact Second-Scale Vital-Sign Forecasting via Persistence-Anchored Residual Learning}

\author{%
\begin{tabular}{@{}l@{\quad}l@{}}
Lijie~ZHOU & School of Computer Science, University of Nottingham Ningbo China\\
Luran~WANG & School of Mathematical Sciences, University of Nottingham Ningbo China
\end{tabular}}

\maketitle

\begin{abstract}
Short-horizon forecasting of physiological vital signs is essential for real-time signal quality assurance and early anomaly detection in intensive care units. This paper investigates persistence-anchored residual learning, a compact modeling framework that constrains neural forecasters to inherit the stability of persistence baselines while learning context-dependent corrections. We evaluate this approach on four 1\,Hz physiological channels from the BIDMC dataset: heart rate (HR), pulse rate (PULSE), respiratory rate (RESP), and oxygen saturation (SpO\textsubscript{2}). Given a 60\,s observation window, the method centers each channel on its most recent valid observation and uses explicit observation masking to handle missing data. \rev{The Persistence-Anchored GRU (PA-GRU) uses a zero-initialized readout on a 32-unit gated recurrent unit and has 5{,}352 parameters. It reproduces persistence at initialization.} Experiments demonstrate that direct forecasting formulations degrade 49.5--68.9\% relative to persistence on validation data, whereas residual formulations consistently improve upon it. With an identical backbone, \rev{PA-GRU} achieves 42.0\% lower MSE than its direct counterpart. On 11 held-out records (899 windows), \rev{PA-GRU} reduces MSE by \rev{12.0\%} versus persistence and \rev{49.4\%} versus a 15\,s linear trend, outperforming both baselines on all test records. Channel-wise analysis reveals a metric-dependent trade-off: RMSE decreases uniformly by 2.5--10.5\% across all channels, while MAE decreases for HR (7.3\%) and PULSE (4.8\%) but increases for RESP (12.8\%) and SpO\textsubscript{2} (32.3\%). These results demonstrate that persistence anchoring provides a robust and efficient framework for compact short-horizon forecasting in resource-constrained clinical monitoring.
\end{abstract}


\section{Introduction}
Intensive care units (ICUs) rely on continuous monitoring of physiological vital signs to guide clinical decision-making. Short-horizon forecasting at 1\,Hz resolution serves both signal quality assessment and early anomaly detection. Deploying such models on bedside monitors, wearables, and edge devices requires compact architectures that balance predictive performance against computational constraints.

At 1\,Hz sampling, \emph{persistence}---projecting the most recent valid observation forward---constitutes a simple yet robust baseline \cite{hyndman2021fpp}. \emph{Direct} neural forecasting learns both level and change simultaneously but may diverge from baselines when trained on limited or noisy data. In contrast, \emph{persistence-anchored forecasting} explicitly constrains the model to reproduce persistence at initialization and learns only residual corrections.

Prior studies use neural and classical models for physiological forecasting at longer horizons \cite{masum2019forecasting,chang2024diffusion,ahmed2023multivariate}. We address three gaps: (i) systematic evaluation of residual versus direct formulations on a record-disjoint benchmark; (ii) quantification of metric-dependent trade-offs (mean squared error (MSE), root mean squared error (RMSE), mean absolute error (MAE)) across channels; (iii) a 5{,}352-parameter architecture suitable for embedded deployment.

\textbf{Contributions:} (1) We formulate a compact persistence-anchored residual framework PA-GRU, that combines output anchoring, input recentering, observation masking, and a zero-initialized readout safeguard, and show via ablation that output anchoring and input recentering drive the primary inductive bias. (2) Under a strict record-disjoint BIDMC benchmark, we show that unconstrained direct models degrade sharply relative to persistence, whereas PA-GRU consistently improves validation MSE and outperforms persistence across all 11 held-out test records. (3) We expose a channel-wise RMSE–MAE trade-off under squared-error training and examine its implications for bedside clinical monitoring.

\section{Related Work}

\textbf{Physiological forecasting.} Masum \emph{et al.}~\cite{masum2019forecasting} applied long short-term memory (LSTM) and convolutional neural network (CNN) models to forecast blood pressure 30 minutes ahead on the Multiparameter Intelligent Monitoring in Intensive Care II (MIMIC-II) database~\cite{saeed2011mimic2}. Chang \emph{et al.}~\cite{chang2024diffusion} developed a transformer--diffusion framework for 10-minute forecasts on MIMIC-III~\cite{johnson2016mimic3}. Ahmed \emph{et al.}~\cite{ahmed2023multivariate} evaluated classical models at horizons up to 180\,s. These studies consider longer forecast horizons than the 10\,s horizon used here.

\rev{Related physiological sensing and clinical prediction studies address non-invasive vital-sign estimation \cite{arefin2025pulsesight, ahamad2026equitable, mamun2026ddream} or downstream event detection such as circulatory failure \cite{hyland2020circulatory} and intraoperative hypotension \cite{zhu2025legn}. While clinically complementary, these methods target estimation or classification over longer horizons rather than compact, second-scale multi-channel forecasting. }


\textbf{Residual modeling and baselines.} Forecasting studies emphasize evaluating learned models alongside simple baselines \cite{hyndman2021fpp,makridakis2020m4}. Residual modeling appears in gradient boosting \cite{friedman2001greedy}, differenced autoregressive integrated moving average (ARIMA) \cite{box2015time}, hybrid ARIMA--neural forecasting \cite{zhang2003hybrid}, and neural basis expansion networks such as N-BEATS and NBEATSx \cite{oreshkin2020nbeats,olivares2023nbeatsx}. Haugsdal \emph{et al.}~\cite{haugsdal2023persistence} initialized transformers to reproduce persistence. We apply persistence anchoring to a compact gated recurrent unit (GRU) with explicit observation masking.

\textbf{Missing data mechanisms.} Clinical sequence models use binary indicators for missing observations \cite{che2018grud,lipton2016missing}. Proper data partitioning is critical to avoid leakage in clinical machine learning \cite{saeb2017approximate,kapoor2023leakage}. The BIDMC PPG and Respiration Dataset \cite{pimentel2018bidmc,pimentel2017toward,pollard2026physionet} provides standardized physiological waveforms for algorithm development.

\section{Methodology}

\subsection{Problem Formulation and Windowing Protocol}

We consider multivariate short-horizon forecasting over four 1\,Hz physiological channels ($C=4$): heart rate (HR) and pulse rate (PULSE) in beats per minute (bpm), respiratory rate (RESP) in breaths per minute (brpm), and peripheral oxygen saturation (SpO\textsubscript{2}) in percentage. At window start time $t_0$, let $\mathbf{X} \in \mathbb{R}^{L \times C}$ denote the 60\,s historical sequence ($L=60$) and $\mathbf{Y} \in \mathbb{R}^{H \times C}$ denote the subsequent 10\,s target trajectory ($H=10$), accompanied by binary observation masks $\mathbf{M}^{\mathrm{in}} \in \{0,1\}^{L \times C}$ and $\mathbf{M}^{\mathrm{out}} \in \{0,1\}^{H \times C}$.

A raw measurement $x_{t,c}$ is marked valid ($m_{t,c}=1$) if it is finite, strictly positive, and—for SpO\textsubscript{2}—no greater than $100\%$. Missing or invalid readings are never imputed with nominal clinical values. Sliding windows are extracted along each recording with a 5\,s stride; to ensure reliable local context and evaluable targets without synthetic gap-filling, a window is retained only if every channel achieves at least $80\%$ valid observations in both the 60\,s history and the 10\,s forecast horizon. To prevent cross-split leakage, channel-wise means $\mu_c$ and standard deviations $\sigma_c$ are estimated exclusively from valid observations in the training records and used to standardize all splits via $z_{t,c} = (x_{t,c} - \mu_c) / \sigma_c$.

\subsection{Persistence-Anchored Representation}

Because vital signs exhibit strong second-scale autocorrelation but vary substantially in resting baseline across patients, unconstrained models must simultaneously learn absolute signal level and local dynamics. To decouple these two factors, we anchor each channel to its most recent valid historical observation. Specifically, for each channel $c$, let $\tau_c = \max\{t \in \{1,\dots,L\} : m^{\mathrm{in}}_{t,c} = 1\}$ denote the latest valid index (guaranteed to exist under the $80\%$ history gate) and define the normalized persistence anchor as $a_c = z_{\tau_c,c}$. The historical sequence is recentered relative to this anchor with unobserved positions zeroed out:
\begin{equation}
r_{t,c} = (z_{t,c} - a_c) \cdot m^{\mathrm{in}}_{t,c}, \quad t = 1,\dots,L.
\label{eq:recenter}
\end{equation}
Concatenating the recentered trajectory $\mathbf{R} \in \mathbb{R}^{L \times C}$ with the observation mask $\mathbf{M}^{\mathrm{in}}$ yields the eight-channel encoder input $\mathbf{U} = [\mathbf{R};\, \mathbf{M}^{\mathrm{in}}] \in \mathbb{R}^{L \times 2C}$. Explicit mask concatenation disambiguates a true zero deviation ($z_{t,c} = a_c$, $m^{\mathrm{in}}_{t,c} = 1$) from a missing measurement ($m^{\mathrm{in}}_{t,c} = 0$).

\begin{figure*}[t]
\centering
\includegraphics[width=\textwidth]{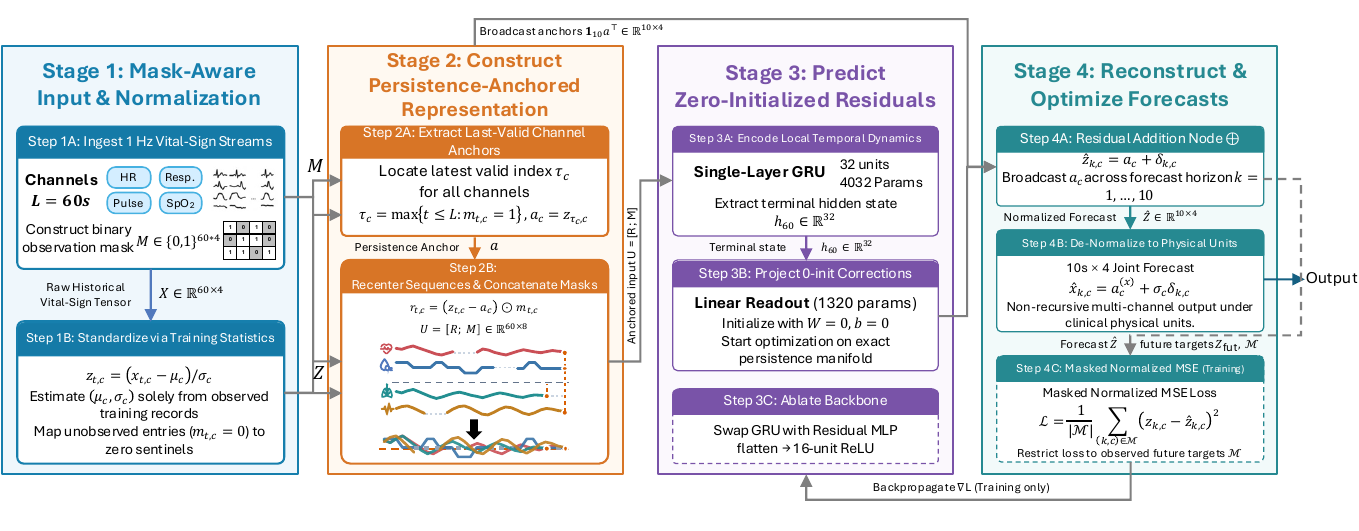}
\caption{\rev{PA-GRU} forecasting pipeline. The encoder centers observed values relative to the last valid measurement and predicts residual corrections.}
\label{fig:pipeline}
\end{figure*}

By construction, pairing input recentering with output anchoring enforces exact \emph{level-shift equivariance}: shifting a channel's historical baseline by any constant $\Delta_c$ leaves $\mathbf{R}$ invariant while shifting the reconstructed forecast by exactly $\Delta_c$. This inductive bias restricts the neural backbone to modeling local relative dynamics rather than memorizing patient-specific operating levels. Fig.~\ref{fig:pipeline} summarizes the complete pipeline.

\subsection{Compact Architecture and Masked Objective}

To satisfy bedside memory and latency constraints, \rev{PA-GRU} uses a single-layer GRU \cite{cho2014gru} with $d_h = 32$ hidden units processing $\mathbf{U} \in \mathbb{R}^{60 \times 8}$ sequentially to produce the terminal hidden state $\mathbf{h}_L \in \mathbb{R}^{32}$ (4{,}032 parameters). A linear readout maps $\mathbf{h}_L$ directly to the full multi-step residual matrix $\boldsymbol{\Delta} \in \mathbb{R}^{H \times C}$ ($32 \times 40 + 40 = 1{,}320$ parameters), yielding 5{,}352 trainable parameters in total ($\approx 21$\,KB in FP32). Predicting all $H=10$ steps jointly in a single forward pass avoids autoregressive error accumulation and keeps inference deterministic and low-latency.

The readout weights and biases are zero-initialized ($\mathbf{W}=\mathbf{0}$, $\mathbf{b}=\mathbf{0}$), ensuring $\delta_{k,c}=0$ and hence exact persistence equivalence ($\hat{z}_{k,c} = a_c$) at epoch~0 before gradient updates begin. Model parameters are optimized by minimizing the masked normalized MSE over observed future targets:
\begin{equation}
\mathcal{L} = \frac{1}{|\mathcal{M}|} \sum_{(k,c) \in \mathcal{M}} \bigl(z_{k,c} - (a_c + \delta_{k,c})\bigr)^2,
\label{eq:loss}
\end{equation}
where $\mathcal{M} = \{(k,c) : m^{\mathrm{out}}_{k,c} = 1\}$ is the set of observed future step--channel pairs ($k=1,\dots,H$) and $\delta_{k,c}$ is the predicted normalized residual. Computing the loss in standardized space balances gradient contributions across channels with disparate physical scales (e.g., bpm vs.\ $\text{SpO}_2$ percentage points) without imputing missing targets. Forecasts are mapped back to physical units via $\hat{x}_{k,c} = x_{\tau_c,c} + \sigma_c \delta_{k,c}$.

\subsection{Baselines and Controlled Ablation Formulations}

We evaluate PA-GRU against simple analytical, direct neural, and alternative residual formulations under the identical windowing and masking protocol:
\begin{itemize}
\item \emph{Persistence} projects the last valid value forward ($\hat{z}_{k,c}=a_c$).
\item \emph{15\,s Linear Trend} fits a causal ordinary least-squares slope $\beta_c$ over valid observations in the final 15\,s of the history window and extrapolates linearly from the last valid timestamp $\tau_c$, falling back to persistence whenever fewer than two valid points are present.
\item \emph{Direct GRU and Direct CNN} predict $\hat{z}_{k,c}$ directly from standardized values and masks $[\mathbf{Z};\, \mathbf{M}^{\mathrm{in}}]$ with Xavier initialization and neither input recentering nor output anchoring. Direct GRU shares the exact 5{,}352-parameter backbone of PA-GRU.
\item \emph{Alternative Residual Backbones} keep the persistence-anchored representation while swapping the temporal encoder: \emph{Res.\ MLP} (8{,}376 parameters) flattens $\mathbf{U}$ through a 16-unit ReLU layer with a zero-initialized readout, and \emph{Residual Ridge} fits a closed-form $\ell_2$-regularized linear model over the 480-dimensional anchored features.
\end{itemize}

To isolate the contribution of each design component on the validation split, we further define four controlled ablation switches: disabling output anchoring (\texttt{anchor-output-off}), disabling input recentering (\texttt{center-input-off}), replacing zero readout initialization with standard initialization (\texttt{zero-init-off}), and an alternative missing-data strategy (\texttt{LOCF-input}) that forward-fills unobserved inputs and removes mask multiplication. We also compare alternative masked objectives ($\ell_1$ and Huber loss with $\delta=1.0$) using the identical PA-GRU backbone.

\section{Experimental Setup}

\textbf{Dataset.} The BIDMC PPG and Respiration Dataset v1.0.0 \cite{pimentel2018bidmc,pimentel2017toward,pollard2026physionet} comprises 53 eight-minute adult ICU recordings at 1\,Hz, capturing electrocardiogram (ECG)-derived HR, photoplethysmogram (PPG)-derived PULSE, RESP, and SpO\textsubscript{2}. To prevent temporal leakage across train/validation/test splits while preserving record-level independence, we partition entire recordings rather than individual windows. The 53 records are shuffled deterministically and allocated such that 31 records constitute the training set, 11 records form the validation set, and the remaining 11 records constitute the held-out test set. The observation quality filter retains 2{,}483 training windows, 861 validation windows, and 899 of 913 candidate test windows after applying the 80\% observation-rate criterion.

\textbf{Training protocol.} Neural models train with the AdamW optimizer \cite{loshchilov2019adamw} ($\text{lr}=10^{-3}$, batch size 64, gradient norm clipping 5.0, maximum 150 epochs, early stopping after 20 epochs of stagnant validation performance). We report results across multiple random seeds to assess stability. For each architecture, the checkpoint achieving the lowest validation masked normalized MSE is selected and evaluated once on the independent test set.

\textbf{Computational cost.} Training on NVIDIA RTX A5000 GPU averages 8.2 minutes per seed for \rev{PA-GRU}. Ablation experiments require 20--46 seconds per configuration. Inference on the test set (899 windows) is 0.16\,ms per window on GPU or 2.6\,ms on CPU. The 5{,}352-parameter model occupies 21\,KB in single-precision format.

\section{Results}

\subsection{Validation Performance}

Table~\ref{tab:ablation} summarizes validation performance across forecasting formulations and architectures. The direct GRU and direct CNN exhibit substantially degraded performance relative to the persistence baseline, with mean MSE exceeding that of persistence by 49.5\% and 68.9\%, respectively. This degradation confirms that unconstrained neural forecasting can diverge from empirically validated baselines when no structural constraints are imposed.

\begin{figure*}[t]
\centering
\begin{minipage}{0.90\linewidth}
\centering
\includegraphics[width=\linewidth]{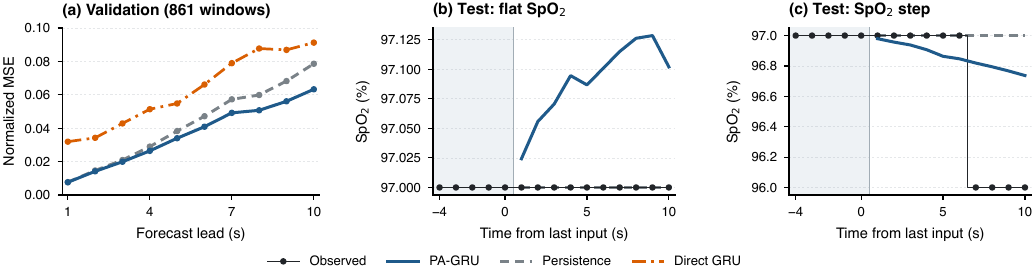}
\caption{\rev{BIDMC forecast error and trajectories.  Shading marks the last five seconds of input.}}
\label{fig:forecast_behavior}
\end{minipage}
\end{figure*}

In contrast, the residual formulations consistently improve upon persistence. With an identical 32-unit GRU encoder, \rev{PA-GRU} reduces mean MSE by 42.0\% relative to the direct GRU (0.03658 versus 0.06307) and achieves a 13.3\% improvement over persistence. All eight residual runs (five \rev{PA-GRU}, three \rev{residual} MLP) exhibit lower MSE than persistence, demonstrating the robustness of the anchoring mechanism across random initialization. \rev{On the 861 matched validation windows, PA-GRU had lower normalized MSE than persistence and Direct GRU at each of the ten forecast leads (Fig.~\ref{fig:forecast_behavior}a).}

\begin{table}[t]
\centering
\caption{Validation performance (11 records, 861 windows).}
\label{tab:ablation}
\setlength{\tabcolsep}{3pt}
\begin{tabular}{@{}llccc@{}}
\toprule
Formulation & Method (Runs) & Mean $\pm$ SD & Best & $\Delta$ vs.\ Pers. \\
\midrule
Baseline & Persistence & 0.04218 & 0.04218 & -- \\
Baseline & 15\,s Linear & 0.06964 & 0.06964 & $+65.1\%$ \\
\midrule
Direct & Direct CNN (1) & 0.07125 & 0.07125 & $+68.9\%$ \\
Direct & Direct GRU (2) & $0.06307 \pm 0.00045$ & 0.06262 & $+49.5\%$ \\
\midrule
Residual & Res. MLP (3) & $0.03663 \pm 0.00005$ & 0.03658 & $-13.2\%$ \\
Residual & \rev{PA-GRU} (5) & $\mathbf{0.03658} \pm 0.00034$ & \textbf{0.03624} & $\mathbf{-13.3\%}$ \\
\bottomrule
\end{tabular}
\end{table}

\subsection{Test Performance}

\begin{figure}[!ht]
\centering
\includegraphics[width=\linewidth]{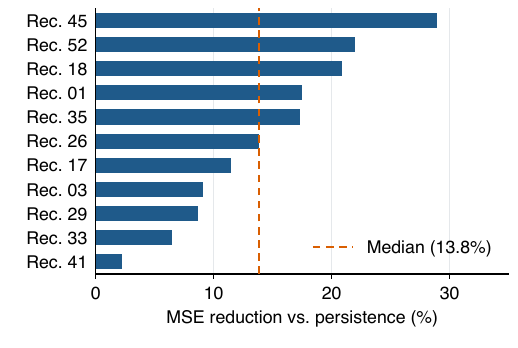}
\caption{\rev{Per-record normalized MSE reduction of PA-GRU relative to persistence across the 11 held-out BIDMC test records. The dashed line marks the 13.8\% record-level median. The pooled reduction is 12.0\%. PA-GRU outperforms both persistence and the 15\,s linear trend on every test record.}}
\label{fig:record_reduction}
\end{figure}

\rev{PA-GRU} was evaluated on 11 held-out records comprising 899 eligible windows.  The test MSE of 0.05178 represents a 12.0\% reduction relative to persistence and a 49.4\% reduction relative to the 15\,s linear trend. The model achieved lower MSE than persistence on every one of the 11 held-out records, with reductions ranging from 2.3\% (record 41) to 28.9\% (record 45) and a median improvement of 13.8\% \rev{(Fig.~\ref{fig:record_reduction})}.

Although absolute test MSE is higher than on validation for both PA-GRU (0.05178 vs.\ 0.03624) and persistence (0.05885 vs.\ 0.04218, +39.5\%), reflecting greater short-term variability in the held-out records, PA-GRU maintains a consistent relative MSE reduction (12.0\% vs.\ 13.3\% validation mean) across all 11 records.

Post-hoc paired statistical tests provide evidence of consistent improvement: one-sided paired $t$-test yields $p=0.0076$ and Wilcoxon signed-rank test yields $p=0.0005$. We emphasize that these are descriptive post-hoc analyses rather than preregistered confirmatory tests.

\subsection{Channel-Wise Error Analysis}

Table~\ref{tab:channels} reports MAE and RMSE for each channel in physical units. \rev{PA-GRU} achieves consistent RMSE reductions across all channels, ranging from 2.5\% for RESP to 10.5\% for HR.

In contrast, the MAE pattern reveals a metric-dependent trade-off: HR and PULSE exhibit lower absolute error (-7.3\% and -4.8\%), while RESP and SpO\textsubscript{2} display higher MAE (+12.8\% and +32.3\%) despite lower MSE. 
\rev{On the held-out test set, 79.9\% of observed SpO\textsubscript{2} targets and 69.5\% of observed RESP targets equaled the persistence anchor. For both channels, the absolute error added on those targets exceeded the reduction on targets that changed, increasing MAE. The reduction in squared error on changed targets was large enough to lower overall RMSE. Figures~\ref{fig:forecast_behavior}b and~\ref{fig:forecast_behavior}c illustrate the two behaviors in SpO\textsubscript{2}.}


\begin{table}[t]
\centering
\caption{Channel-wise test error (899 windows, native units).}
\label{tab:channels}
\setlength{\tabcolsep}{4.0pt}
\begin{tabular}{@{}lcccccc@{}}
\toprule
& \multicolumn{3}{c}{MAE} & \multicolumn{3}{c}{RMSE} \\
\cmidrule(lr){2-4}\cmidrule(lr){5-7}
Channel & \rev{PA-GRU} & Pers. & $\Delta$ & \rev{PA-GRU} & Pers. & $\Delta$ \\
\midrule
HR                   & 1.715 & 1.849 & $-7.3\%$  & 2.935 & 3.281 & $-10.5\%$ \\
PULSE                & 1.457 & 1.530 & $-4.8\%$  & 2.876 & 3.166 & $-9.1\%$ \\
\rev{RESP}           & \rev{0.480} & \rev{0.426} & \rev{$+12.8\%$} & \rev{0.914} & \rev{0.937} & \rev{$-2.5\%$} \\
SpO\textsubscript{2} & 0.289 & 0.218 & $+32.3\%$ & 0.479 & 0.509 & $-6.0\%$ \\
\bottomrule
\end{tabular}
\end{table}

\subsection{Ablation Studies}

Table~\ref{tab:ablation_full} reports ablation results on the BIDMC validation set. Removing the persistence anchor from the output (anchor-output-off) degrades validation MSE to 0.09168, a \rev{153.0\%} increase relative to \rev{PA-GRU} (0.03624), confirming that unconstrained prediction diverges from the baseline. Removing input centering (center-input-off) increases MSE to 0.04015, a 10.8\% degradation. Zero initialization (zero-init-off) has minimal impact (0.03635 versus 0.03624), suggesting that the residual formulation itself provides the primary inductive bias.

Last-observation-carried-forward imputation (LOCF), which replaces masked inputs with forward-filled values and removes the observation mask, achieves 0.03632, comparable to \rev{PA-GRU}. This demonstrates that explicit masking is not strictly necessary when missing values are appropriately imputed, though LOCF conflates input preprocessing with mask removal and should be interpreted as an alternative missing-data strategy rather than a pure mask ablation.

Under the $\geq 80\%$ availability gate, LOCF achieves accuracy comparable to explicit masking; however, we retain explicit mask concatenation as the default design because it preserves the missing as a distinct signal state without synthetic carry-forward values, facilitating downstream artifact flagging and extension to higher-dropout regimes. 

Alternative loss functions yield mixed results: Huber loss ($\delta=1$) achieves 0.03613, slightly outperforming MSE, while $\ell_1$ (MAE) loss increases validation MSE to 0.03667. Ridge regularization ($\lambda=0.01$) has negligible impact (0.03667).

\begin{table}[t]
\centering
\caption{Ablation study on BIDMC validation set.}
\label{tab:ablation_full}
\setlength{\tabcolsep}{4.5pt}
\begin{tabular}{@{}lcc@{}}
\toprule
Configuration & Val MSE & $\Delta$ vs.\ \rev{PA-GRU} \\
\midrule
\rev{PA-GRU} & 0.03624 & -- \\
\midrule
anchor-output-off & 0.09168 & $+153.0\%$ \\
center-input-off & 0.04015 & $+10.8\%$ \\
zero-init-off & 0.03635 & $+0.3\%$ \\
LOCF-input & 0.03632 & $+0.2\%$ \\
\midrule
Huber loss ($\delta=1$) & 0.03613 & $-0.3\%$ \\
$\ell_1$ (MAE) loss & 0.04069795 & $+12.3\%$ \\
Ridge ($\lambda=0.01$) & 0.03667 & $+1.2\%$ \\
\bottomrule
\end{tabular}
\end{table}

\subsection{Cross-Dataset Evaluation}

We evaluated the frozen BIDMC-trained PA-GRU and its training-set normalizer on a continuous 45.8-hour numerics record and a 50-record cohort from the MIMIC-III Waveform Database Matched Subset~v1.0~\cite{johnson2016mimic3,pollard2026physionet,moody2020mimic3matched}. We screened 106 distinct patients in a fixed-seed order and kept the first 50 with native 1\,Hz records containing at least 70 consecutive seconds of simultaneous HR, PULSE, RESP, and SpO\textsubscript{2} coverage. The BIDMC validity rules and 60\,s/10\,s windowing protocol yielded 26{,}551 and 1{,}128{,}397 eligible windows, respectively.

As summarized in Table~\ref{tab:mimic_transfer}, PA-GRU reduced pooled normalized MSE relative to persistence by 8.0\% on the 45.8-hour recording (0.22719 vs.\ 0.24688) and by 8.3\% across the 50-record cohort (0.15325 vs.\ 0.16709; 50.1\% below the 15\,s linear trend at 0.30692), outperforming persistence on all 51 evaluated recordings. These frozen-model results demonstrate that the persistence-anchored residual dynamics learned from 8-minute BIDMC segments transfer reliably to multi-hour continuous ICU recordings.

\begin{table}[t]
\centering
\caption{\rev{Cross-dataset evaluation on MIMIC-III. Window counts include only eligible windows. MSE reduction is relative to persistence.}}
\label{tab:mimic_transfer}
\setlength{\tabcolsep}{3pt}
\begin{tabular}{@{}lrrrr@{}}
\toprule
& & \multicolumn{2}{c}{\rev{Normalized MSE}} & \\
\cmidrule(lr){3-4}
\rev{Sample} & \rev{Windows} & \rev{PA-GRU} & \rev{Pers.} & \rev{Reduction} \\
\midrule
\rev{45.8-hour recording} & \rev{26,551} & \rev{0.22719} & \rev{0.24688} & \rev{8.0\%} \\
\rev{50-record subset} & \rev{1,128,397} & \rev{0.15325} & \rev{0.16709} & \rev{8.3\%} \\
\bottomrule
\end{tabular}
\end{table}

\section{Discussion}

\subsection{Key Findings}

The consistent outperformance of residual formulations over persistence---achieved with only 5{,}352 parameters---demonstrates that compact, anchored neural architectures provide meaningful gains in second-scale physiological forecasting. The persistence-anchored design ensures that the model inherits baseline stability at initialization while retaining capacity to learn context-dependent corrections. This addresses a fundamental challenge in supervised time-series forecasting: unconstrained neural networks may diverge from empirically validated simple baselines, particularly when training data are limited or observation patterns are irregular.

The similar validation performance of \rev{PA-GRU} and residual MLP (0.03658 versus 0.03663 MSE) suggests that sequential modeling offers marginal benefit over direct regression in this setting, though we favor \rev{PA-GRU} for its memory efficiency and temporal inductive bias.

The divergent behavior of RMSE and MAE for RESP and SpO\textsubscript{2} highlights an important methodological consideration: optimizing for MSE prioritizes reduction of large deviations, potentially at the cost of small systematic bias that increases MAE. This trade-off arises because squared loss assigns disproportionately higher penalty to large errors. In clinical contexts where occasional large deviations may indicate clinically significant events (e.g., sudden desaturation, respiratory distress), the RMSE-improving behavior of \rev{PA-GRU} may be preferable. Conversely, applications prioritizing average accuracy across stable periods might benefit from alternative loss functions such as Huber or quantile loss.

\subsection{Clinical Deployment Considerations}

Occupying 21\,KB in single-precision format and executing in 2.6\,ms per window on a standard CPU (0.16\,ms on GPU), PA-GRU fits comfortably within the memory and latency budgets of bedside monitors and embedded processors such as ARM Cortex-A hardware. This compact footprint enables continuous 1\,Hz forecasting directly at the bedside without offloading physiological streams to external servers. In routine ICU monitoring, forecast residuals can help flag abrupt sensor artifacts whenever incoming measurements deviate sharply from short-term predictions, while the 10,s projected trajectories supply localized trend context ahead of sudden physiological shifts.

From an error-metric perspective, PA-GRU's uniform RMSE reduction across all four channels aligns well with monitoring objectives that prioritize containing sudden, large excursions over maintaining exact point-wise matching during stationary intervals. Where minimal average absolute error on piecewise-constant signals such as SpO\textsubscript{2} and RESP is the primary goal, substituting Huber or hybrid losses within the same persistence-anchored architecture offers a straightforward alternative.

\subsection{Future Directions}

 While our preliminary MIMIC-III check indicates encouraging transfer to longer recordings, formal multi-center validation across broader patient cohorts and higher-dropout wearable settings remains for future work. In addition, this work evaluates short-horizon trajectory accuracy rather than downstream alarm logic; integrating PA-GRU with adjudicated clinical alarm endpoints is a natural next step toward bedside deployment.

\section{Conclusion}

This paper investigated persistence-anchored residual learning as a compact, structurally grounded framework for second-scale vital-sign forecasting. Whereas unconstrained direct forecasters degrade substantially relative to simple baselines on limited 1Hz ICU recordings, coupling input recentering with output persistence anchoring—supported by explicit observation masking and a zero-initialized readout safeguard—confines learning to local relative dynamics while preserving baseline stability. With only 5{,}352 parameters (21KB in single precision; 2.6ms CPU inference), PA-GRU reduces held-out test MSE by 12.0\% against persistence and 49.4\% against a 15s linear trend across all 11 BIDMC test records, and sustains 8.0\%--8.3\% MSE reductions across all 51 extended MIMIC-III recordings without fine-tuning. Beyond aggregate accuracy, channel-wise evaluation exposes a systematic RMSE--MAE trade-off under squared-error optimization, where uniform RMSE reductions coexist with elevated MAE on piecewise-constant channels such as RESP and SpO\textsubscript{2}. Collectively, these findings suggest that in resource-constrained physiological monitoring, principled structural inductive bias and metric-aligned objective design are more consequential than model scale.

\IEEEtriggeratref{9}

\end{document}